\pdfoutput=1
\documentclass[letterpaper]{article} 
\usepackage[preprint]{aaai2027_arxiv}
\usepackage[hyphens]{url} 
\usepackage{graphicx} 
\usepackage{natbib} 
\usepackage{caption} 
\usepackage{amsmath}
\usepackage{amssymb}
\usepackage{colortbl}
\usepackage{multirow}
\definecolor{rankfirst}{RGB}{255,128,128}
\definecolor{ranksecond}{RGB}{255,191,128}
\definecolor{rankthird}{RGB}{255,244,158}
\newcommand{\thickhline}{\noalign{\hrule height 0.8pt}}
\usepackage[colorlinks=true,linkcolor=blue!55!black,citecolor=blue!55!black,urlcolor=blue!55!black]{hyperref}
\title{WorldWithin: Native 3D Scene Generation in World Space with Video Diffusion Priors}
\author{
    Zeyi Zheng\equalcontrib\textsuperscript{\rm 1},
    Xinyang Li\equalcontrib\textsuperscript{\rm 2,\rm 3},
    Peng Wang\textsuperscript{\rm 3},
    Yan-Pei Cao\textsuperscript{\rm 3},
    Ran Yi\textsuperscript{\rm 1}\corresponding
}
\affiliations{
    \textsuperscript{\rm 1}Shanghai Jiao Tong University\\
    \textsuperscript{\rm 2}Xiamen University\\
    \textsuperscript{\rm 3}VAST\\
    Feynman666@sjtu.edu.cn
}

\begin{document}

\maketitle
\thispagestyle{plain}

\begin{abstract}
Conventional camera-conditioned video diffusion models generate view-space video latents rather than a persistent world-space scene, requiring post-hoc lifting or reconstruction to obtain an explicit 3D asset. We present WorldWithin, a native 3D scene generator in world space with video diffusion priors. It maintains learnable scene registers alongside video tokens under shared text, image, and camera conditions. Registers interact with one another and integrate multiview video states, while directed self-attention preserves the original video path. An anchor-local decoder maps the resulting scene states to a unified 3D Gaussian scene. Joint learning of video and scene states first uses structured initialization to establish register-to-scene correspondence, then refines geometry and appearance through novel-view differentiable rendering with depth regularization. Scene distillation with video diffusion scoring then reduces the joint video and scene generator to four sampling steps. The video diffusion scorer supplies distribution-matching signals to both direct video latents and latents rendered from the generated 3DGS. WorldWithin achieves strong 3D and photometric consistency for both T2V and I2V, including on single-image-conditioned WorldScore-Static, while producing a scene that can be repeatedly rendered along new camera trajectories.
\end{abstract}

\begin{links}
    \link{Project Page}{https://lynne2k.github.io/WorldWithin/}
\end{links}

\section{Introduction}

Camera-conditioned video diffusion models can synthesize visually coherent views along prescribed camera trajectories. This capability has made video priors attractive for world generation, where a generated sequence should remain consistent as the camera moves through a scene \citep{zhang2024worldconsistentvideodiffusionexplicit,gao2024cat3dcreate3dmultiview}. Yet a generated video is not itself a scene asset. Its content is commonly represented by view-space frames or transient denoising latents; once sampling ends, there is no explicit state that can be inspected, retained, or rendered from a new trajectory. For world generation, we seek both: a camera-conditioned video and a persistent representation that describes the same scene in world space.

\begin{figure}[!t]
\centering
\includegraphics[width=\linewidth]{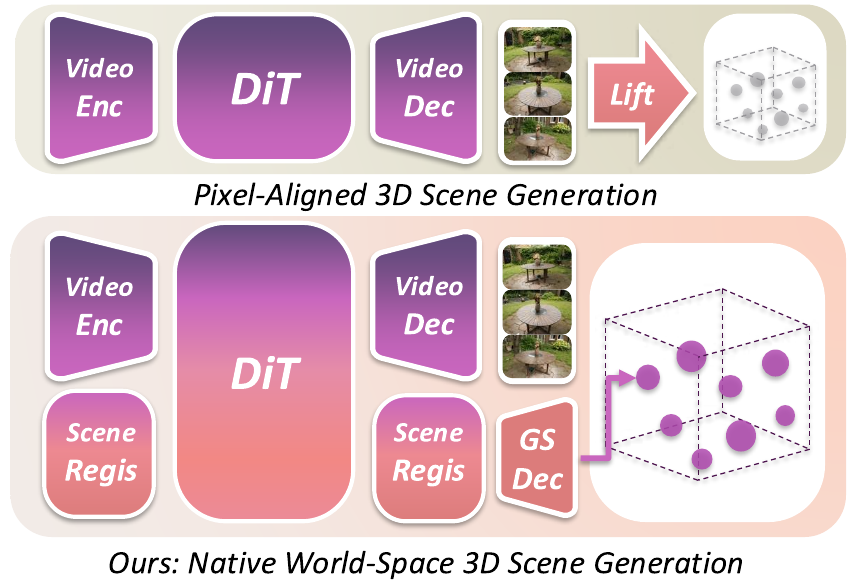}
\caption{Scene-generation paradigms. A common pipeline forms a 3D scene after decoding multiview outputs (top); WorldWithin maintains a persistent scene state during denoising and decodes it into one world-space 3DGS (bottom).}
\label{fig:posthoc_vs_native}
\end{figure}

Figure~\ref{fig:posthoc_vs_native} contrasts conventional pipelines with WorldWithin. Some methods generate multiview images for subsequent reconstruction \citep{gao2024cat3dcreate3dmultiview,go2026textto3dstitchingmultiviewreconstruction}, while others integrate Gaussian decoding into the generative model \citep{schwarz2025generativegaussiansplattinggenerating,go2025videorfsplatdirectsceneleveltextto3d,li2025flashworldhighquality3dscene}. Integrated decoders commonly predict primitives from view-indexed features or camera rays; geometry-aware variants still retain per-view spatial grids. Repeated surfaces may therefore be duplicated or misaligned across views. Pixel-unaligned tokens have been explored for multiview reconstruction \citep{ren2026tokengsdecoupling3dgaussian,li2026tokensplattokenaligned3d,itkin2026globalsplatefficientfeedforward3d}, but not as a persistent state for conditional scene generation. This motivates a generative scene state independent of source-view pixels and rays.

To our knowledge, \textbf{WorldWithin} is the first camera-conditioned video diffusion model to maintain pixel-unaligned \emph{scene registers} as a persistent generative state alongside video tokens. The registers decode local world-space Gaussian fields rather than primitives along source-view pixels or rays. Directed self-attention preserves the pretrained video path: video tokens attend only to video tokens, while scene registers attend to both token sets. The video mode predicts camera-conditioned video, while the scene mode decodes the registers into one reusable world-space 3D Gaussian Splatting (3DGS) scene \citep{kerbl20233dgaussiansplattingrealtime}.

Learning this state is difficult because rendering gives weak gradients to invisible or redundant primitives. Phase~I therefore uses a temporary view, patch, and local-grid scaffold to establish register-to-scene correspondence and visible, camera-aligned Gaussian fields. Phase~II removes parameter supervision and refines geometry and appearance through novel-view rendering; the scaffold is neither ground-truth geometry nor a permanent pixel assignment.

Finally, scene distillation reduces sampling to four steps. Each predicted scene is rendered and encoded as feedback for the next step, while a frozen camera-conditioned video diffusion scorer evaluates both direct video and rendered scene latents. Gradients through rendered samples make the 3D scene part of distillation rather than a passive readout.

Our contributions are threefold:
\begin{itemize}
    \item We introduce \textbf{WorldWithin}, a native scene-generation architecture that maintains pixel-unaligned scene registers alongside video tokens to jointly generate camera-conditioned video and a persistent world-space 3DGS under a compact, fixed Gaussian budget, achieving strong 3D and photometric consistency.
    \item Structured initialization temporarily assigns visible local Gaussian fields to scene registers, enabling stable optimization with novel-view rendering gradients.
    \item Video diffusion scoring propagates distribution-matching signals through rendered scene latents and distills the joint generator to four steps, enabling 3-second inference.
\end{itemize}

\section{Related Work}

\subsection{Camera-Conditioned Scene Generation}

Camera-conditioned video generation provides a multiview prior for scene generation, complementing task-driven 3D layout synthesis \citep{hao2025mesatask}. WVD jointly models RGB and world coordinates \citep{zhang2024worldconsistentvideodiffusionexplicit}. CAT3D and VIST3A generate views for a separate reconstruction stage \citep{gao2024cat3dcreate3dmultiview,go2026textto3dstitchingmultiviewreconstruction}, whereas GGS, VideoRFSplat, and FlashWorld integrate pixel-aligned Gaussian decoding \citep{schwarz2025generativegaussiansplattinggenerating,go2025videorfsplatdirectsceneleveltextto3d,li2025flashworldhighquality3dscene}. PixWorld predicts pixel-aligned Gaussians in pixel space, while OneWorld diffuses geometry-aware, view-indexed token grids before Gaussian decoding \citep{gao2026pixworldunifying3dscenegenerationreconstruction,gao2026oneworldtamingscenegeneration3d}. WorldWithin instead maintains a pixel-unaligned scene state in the video Transformer while preserving its video path.

\subsection{Feedforward Gaussian Reconstruction}

Beyond per-scene 3DGS advances in fast rendering and adaptive densification \citep{wang2024adrgaussian,wang2026tilegs}, feedforward methods reconstruct 3DGS from posed images \citep{charatan2024pixelsplat3dgaussiansplats,chen2024mvsplatefficient3dgaussian}, while pixel-aligned designs tie primitives to input pixels. TokenGS, TokenSplat, and GlobalSplat relax this via learnable, cross-view, or global scene tokens \citep{ren2026tokengsdecoupling3dgaussian,li2026tokensplattokenaligned3d,itkin2026globalsplatefficientfeedforward3d} to aggregate observed views. WorldWithin instead maintains pixel-unaligned registers inside a conditional video model, jointly generating video and one persistent 3DGS from text or a single image.

\subsection{Few-Step Diffusion Distillation}

Distribution matching distillation (DMD) trains a fast generator by comparing a target score with a score that tracks its current distribution \citep{yin2024onestepdiffusiondistributionmatching}. FlashWorld applies it through cross-mode post-training, using a frozen multiview diffusion model to supply the real score for VAE latents produced by its rendering path \citep{li2025flashworldhighquality3dscene}. WorldWithin applies video diffusion scoring to rendered scene latents within a joint generator whose scene state is carried by scene registers.

\section{Method}

\begin{figure*}[!t]
\centering
\includegraphics[width=0.8\textwidth]{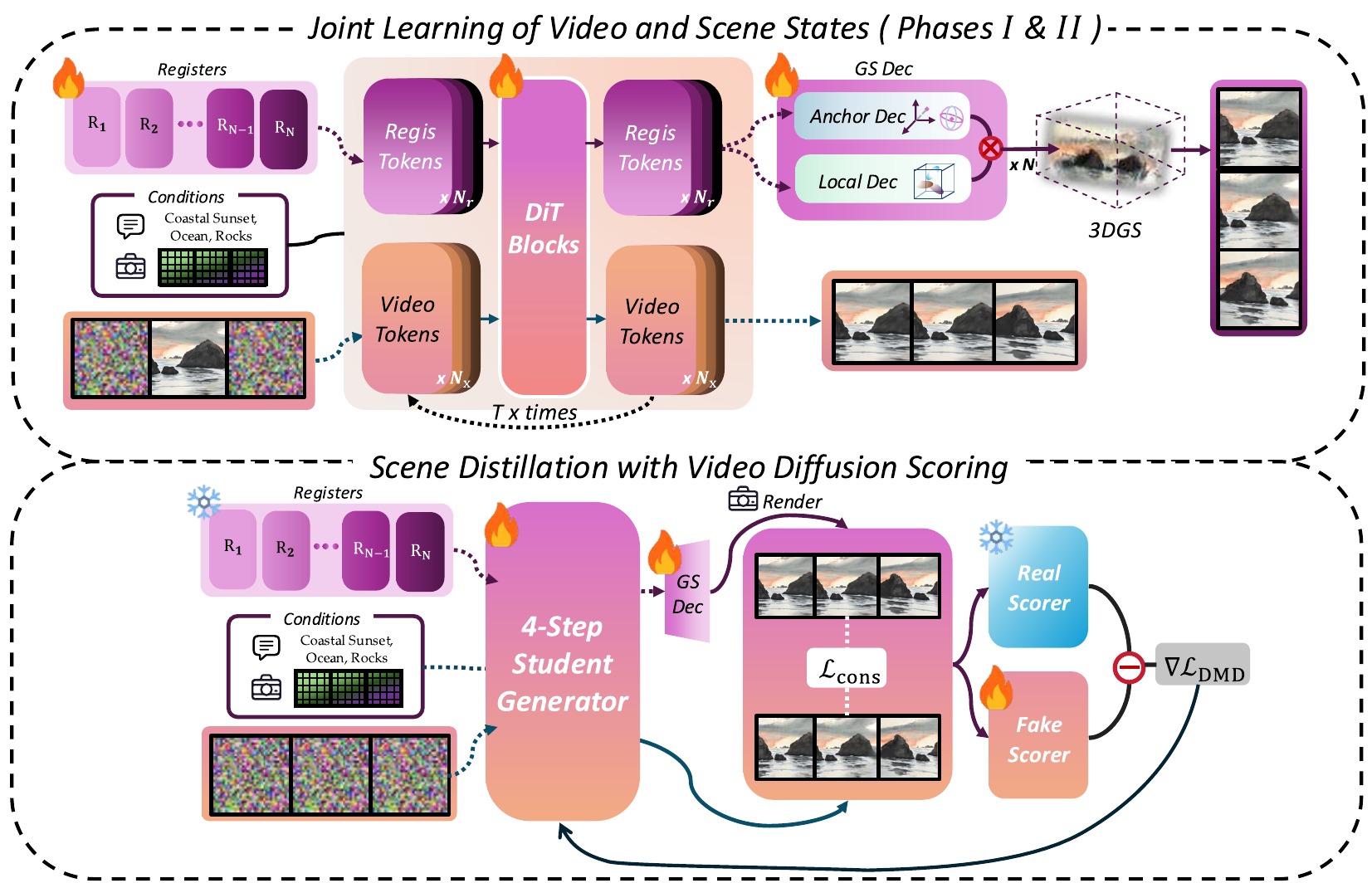}
\caption{Method overview. Joint learning uses Phase~I structured initialization and Phase~II rendering refinement. Four-step scene distillation scores direct video and rendered scene latents, while $\mathcal{L}_{\mathrm{cons}}$ aligns source-camera pairs. Fire and snowflake icons denote trainable and frozen modules.}
\label{fig:training_overview}
\end{figure*}

\subsection{World-Space Scene Generation}
WorldWithin realizes native world-space scene generation by introducing learnable scene registers whose hidden states evolve alongside video tokens and constitute a persistent scene state in a camera-conditioned video DiT. Given text $c$, an optional reference image $I_{\mathrm{ref}}$, and cameras $\mathcal{P}=\{P_v\}_{v=1}^{V}$, one denoising trajectory produces a camera-conditioned video and a static scene $\mathcal{S}$ decoded from the final register states,
\begin{equation}
\mathcal{S}=\{\mathcal{G}_m\}_{m=1}^{M}, \qquad
\hat I_q=\mathcal{R}(\mathcal{S},P_q),
\end{equation}
where $\mathcal{R}$ is a differentiable 3DGS renderer and $P_q$ is any query camera, reusing the same $\mathcal{S}$ for every render.

We initialize WorldWithin from Wan2.2 TI2V 5B \citep{wan2025wanopenadvancedlargescale}. The DiT input concatenates the noisy video latent, camera ray maps, and, for I2V, the reference-image condition latent along the channel dimension before patch embedding. Let $X^\ell\in\mathbb{R}^{N_x\times d}$ and $Z^\ell\in\mathbb{R}^{N_r\times d}$ denote the states of video tokens and learnable scene registers at Transformer layer $\ell$, where $N_x$ and $N_r$ are their respective counts and $d=3072$. We concatenate the scene registers with the video tokens for a masked joint self-attention operation. One layer computes
\begin{equation}
\begin{aligned}
X^{\ell+1} &= F_{\mathrm{video}}(X^\ell;c,I_{\mathrm{ref}},\mathcal{P}), \\
Z^{\ell+1} &= F_{\mathrm{scene}}(X^\ell,Z^\ell;c,I_{\mathrm{ref}},\mathcal{P}).
\end{aligned}
\end{equation}
Video tokens attend only to video tokens, whereas scene registers attend to both token sets. Camera and image conditions enter through video states and reach registers through directed self-attention; cross-attention supplies text to both. At the final layer, $X^L$ predicts video velocity, while the anchor-local decoder maps $Z^L$ to anchors and local Gaussian fields.

For register $i$, the anchor-local decoder uses an anchor head to predict a center $\mathbf{c}_i$, scalar scale $s_i$, and rotation $\mathbf{q}_i$, followed by a shared convolutional decoder that predicts a $12\times12$ field of local primitives. Each primitive $j$ has local position $\Delta\mathbf{x}_{ij}$, opacity $\alpha_{ij}$, local scale $\Delta\mathbf{s}_{ij}$, local rotation $\Delta\mathbf{q}_{ij}$, and spherical harmonic color coefficients. These attributes map to world space as
\begin{equation}
\begin{aligned}
\mathbf{x}_{ij} &= \mathbf{c}_i+\mathbf{R}(\mathbf{q}_i)(s_i\Delta\mathbf{x}_{ij}), \\
\mathbf{s}_{ij} &= s_i\Delta\mathbf{s}_{ij},
\end{aligned}
\end{equation}
\begin{equation}
\mathbf{q}_{ij}=\mathbf{q}_i\otimes\Delta\mathbf{q}_{ij}.
\end{equation}
Here, $\mathbf{R}(\mathbf{q}_i)$ is anchor rotation and $\otimes$ denotes quaternion composition. Anchors define coarse local frames while the convolutional decoder adds detail, producing $M=144N_r$ Gaussians.

\subsection{Joint Learning of Video and Scene States}

Rendering alone cannot reliably initialize random scene registers because invisible or redundant Gaussians receive weak or conflicting gradients. Phase~I therefore assigns each register and local field a visible source-view patch scaffold; Phase~II removes this temporary supervision and refines a unified scene through novel-view rendering (Figure~\ref{fig:training_overview}).

\subsubsection{Phase I: Structured Scene Initialization}

Let $T_\ell$, $H_\ell$, and $W_\ell$ denote the video latent dimensions, and let $(p_t,p_h,p_w)$ be the DiT patch size. We set the number of scene registers equal to the number of patchified video tokens,
\begin{equation}
N_x=\frac{T_\ell}{p_t}\frac{H_\ell}{p_h}\frac{W_\ell}{p_w},
\qquad N_r=N_x.
\end{equation}
At $480\times704$, each frame has a $30\times44$ VAE latent grid. With patch size $(1,2,2)$, our eight-view setting uses $N_x=N_r=8\times15\times22=2640$ tokens. With 144 local primitives per register, this yields 380,160 Gaussians, and $N_r=N_x$ provides a one-to-one Phase~I scaffold.

\begin{figure}[t]
\centering
\includegraphics[width=\linewidth]{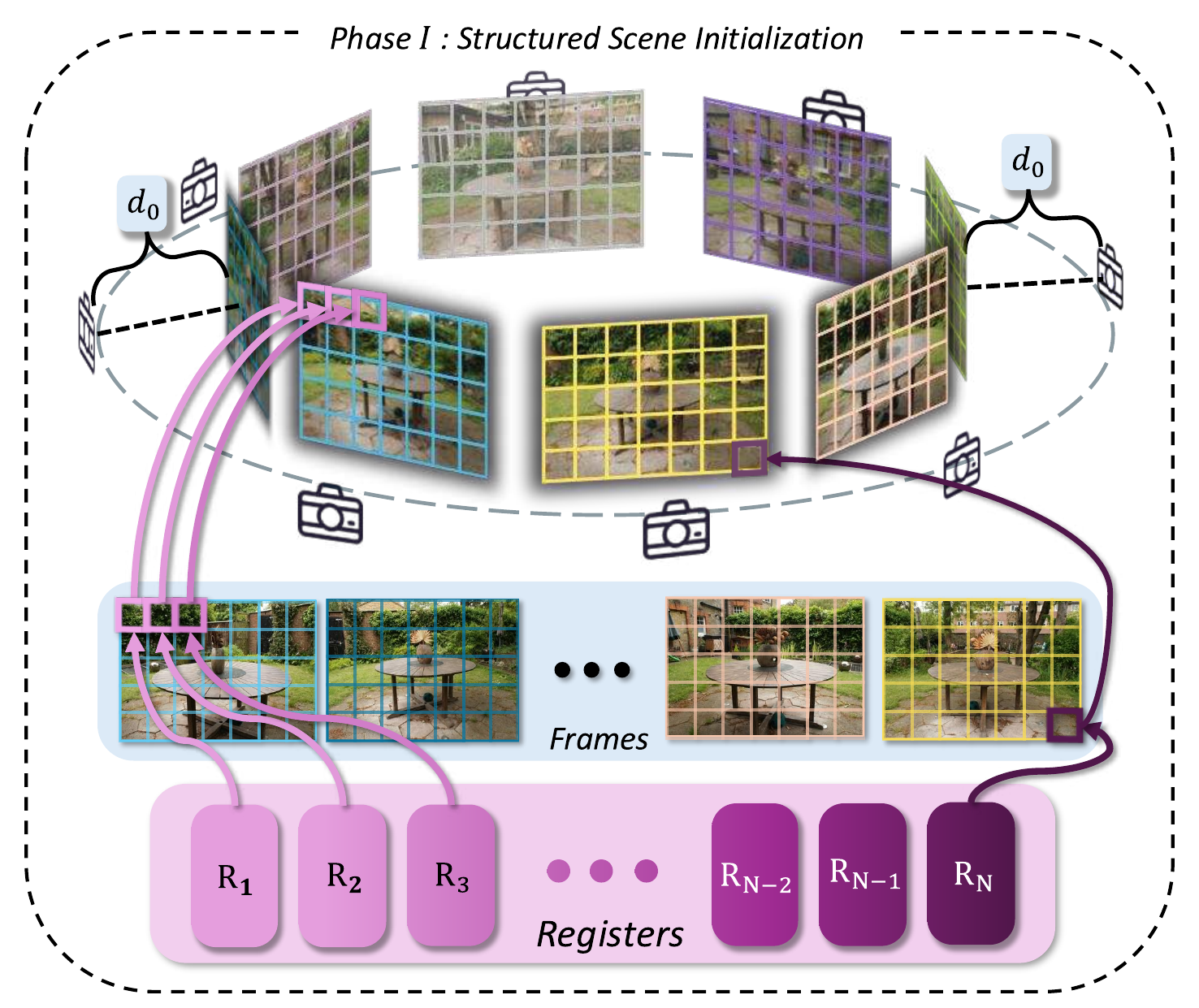}
\caption{Phase~I structured initialization. Registers index source-view patches, and their $12\times12$ Gaussian slots index subregions within each patch. Subregion centers are unprojected at normalized depth $d_0$. This temporary camera-aligned scaffold initializes visible Gaussian fields and is removed in Phase~II.}
\label{fig:phase1_initialization}
\end{figure}

Figure~\ref{fig:phase1_initialization} illustrates the temporary scaffold. For Phase~I, we expand the register index as $i=(v,p)$, where $v$ identifies a source view and $p$ one of its image patches. The corresponding register decodes a $12\times12$ local Gaussian field, with $j\in\{1,\ldots,144\}$ indexing one Gaussian slot. We divide patch $p$ into $12\times12$ subregions and denote the image-space center of subregion $j$ by $\mathbf{u}_{v,p,j}$. We unproject this point at normalized depth $d_0$,
\begin{equation}
\tilde{\mathbf{x}}_{v,p,j}=\pi_{P_v}^{-1}(\mathbf{u}_{v,p,j},d_0),
\qquad d_0=1.
\end{equation}
Unprojecting the center of patch $p$ gives the target anchor center $\tilde{\mathbf c}_{v,p}$. We align its frame to the source camera, set in-plane scales from projected footprints, and assign small normal thickness. Fixed opacity and subregion-average RGB as SH DC coefficients complete $\tilde{\mathcal G}_{v,p,j}$. This visible pseudo plane is neither measured depth nor a final 3D label.

We supervise the anchor center, scalar scale, and rotation with
\begin{equation}
\mathcal{L}_{\mathrm{anchor}}=
\lambda_c\mathcal{L}_{\mathbf c}+
\lambda_s^a\mathcal{L}_{\log s}+
\lambda_q^a\mathcal{L}_{\mathbf q}.
\end{equation}
We also supervise the entire decoded local field rather than only its anchor. With $\hat{\mathcal G}_{v,p,j}$ denoting the Gaussian predicted at slot $j$, the field loss is
\begin{equation}
\begin{aligned}
\mathcal{L}_{\mathrm{field}}={}&
\lambda_x\mathcal{L}_{\mathbf{x}}
+\lambda_\alpha\mathcal{L}_{\alpha}
+\lambda_s\mathcal{L}_{\log \mathbf{s}}\\
&+\lambda_q\mathcal{L}_{\mathbf{q}}
+\lambda_h\mathcal{L}_{\mathrm{SH}}.
\end{aligned}
\end{equation}
These terms compare world positions, opacity, log-scales, rotations, and SH DC color. Position error is normalized by scene scale, the attribute terms use $\ell_1$ distances, and the rotation error is $1-|\langle \hat{\mathbf q}_{v,p,j},\tilde{\mathbf q}_{v,p,j}\rangle|$. In parallel, a small feature head predicts $\hat{\mathbf f}_{v,p}$ from each scene-register state. Its target $\mathbf f_{v,p}$ is the VAE latent average pooled to the patch-token grid, giving
\begin{equation}
\mathcal{L}_{\mathrm{feature}}=
\mathrm{E}_{v,p}\!\left[1-
\frac{\langle\hat{\mathbf f}_{v,p},\mathbf f_{v,p}\rangle}
{\|\hat{\mathbf f}_{v,p}\|_2\|\mathbf f_{v,p}\|_2}\right].
\end{equation}

We retain the video flow-matching objective \citep{lipman2023flowmatchinggenerativemodeling} and optimize
\begin{equation}
\mathcal{L}_{\mathrm{init}}=\mathcal{L}_{\mathrm{FM}}+
\bar w(t)\left(
\mathcal{L}_{\mathrm{anchor}}+
\lambda_f\mathcal{L}_{\mathrm{feature}}+
\lambda_g\mathcal{L}_{\mathrm{field}}
\right).
\end{equation}
The weight $\bar w(t)$ reduces auxiliary scene targets at high noise; Phase~II need not retain this temporary layout.

\subsubsection{Phase II: Rendering Refinement}

Phase~II removes direct Gaussian parameter targets while retaining joint training of the video and scene modes. We sample source and novel cameras, render the single predicted scene, and optimize multiscale RGB reconstruction with a perceptual term \citep{zhang2018unreasonableeffectivenessdeepfeatures}. The objective is
\begin{equation}
\mathcal{L}_{\mathrm{refine}}=
\mathcal{L}_{\mathrm{FM}}+
\lambda_r\mathcal{L}_{\mathrm{render}}+
\lambda_d\mathcal{L}_{\mathrm{pseudo-depth}}+
\mathcal{L}_{\mathrm{reg}}.
\end{equation}
The rendering loss follows a coarse-to-fine curriculum. We first use a low-frequency reconstruction objective so that the Gaussians learn scene coverage and coarse geometry before fitting image details. During this early stage, we apply register-wise Gaussian dropout at the decoder output: we randomly select $50\%$ of the scene registers and jointly omit all Gaussians decoded from each selected register before rendering. This temporarily reduces accumulated opacity along rendering rays and exposes deeper, otherwise occluded Gaussians to stronger novel-view rendering supervision. We remove the dropout once the coarse scene layout has stabilized, then introduce finer reconstruction scales and perceptual supervision. The rendering term is the primary supervision. We use Depth Anything 3 (DA3) \citep{lin2025depth3recoveringvisual} only as a lightweight pseudo-depth regularizer: rendered expected depth and DA3 depth are median normalized per scene, and the loss is restricted to the nearest $75\%$ of valid depth values. Visibility, opacity, depth variance, scale-depth, and shape regularizers stabilize training without replacing novel-view RGB supervision. This phase lets the scene move beyond the temporary Phase~I arrangement while constrained by multiview renders.

\begin{table*}[!t]
\centering
\small
\setlength{\tabcolsep}{2.5pt}
\begin{tabular}{@{}l|c|c|*{5}{c}|*{5}{c}@{}}
\thickhline
\multicolumn{1}{c|}{\multirow{2}{*}{\textbf{Method}}} & \multirow{2}{*}{GS} & \multirow{2}{*}{\shortstack{Time\\Cost}} & \multicolumn{5}{c|}{\rule{0pt}{3.2ex}\textbf{RE10K}} & \multicolumn{5}{c}{\textbf{DL3DV}} \\
& & & \shortstack{Q-Align\\IQA} & \shortstack{CLIP\\IQA+} & \shortstack{CLIP\\Score} & \shortstack{Photometric\\Consistency} & \shortstack{3D\\Consistency} & \shortstack{Q-Align\\IQA} & \shortstack{CLIP\\IQA+} & \shortstack{CLIP\\Score} & \shortstack{Photometric\\Consistency} & \shortstack{3D\\Consistency} \\
\hline
Director3D & \cellcolor{ranksecond}0.52M & 4 min & \cellcolor{rankthird}2.27 & \cellcolor{rankthird}0.42 & \cellcolor{rankthird}31.31 & \cellcolor{ranksecond}0.60 & \cellcolor{ranksecond}0.83 & \cellcolor{rankthird}2.30 & \cellcolor{rankthird}0.46 & \cellcolor{rankthird}31.71 & 0.23 & \cellcolor{rankthird}0.75 \\
Prometheus & \cellcolor{ranksecond}0.52M & \cellcolor{rankthird}21 sec & 2.07 & 0.38 & 30.54 & \cellcolor{rankthird}0.51 & \cellcolor{ranksecond}0.83 & 1.90 & 0.38 & 31.05 & 0.26 & 0.73 \\
SplatFlow & \cellcolor{rankthird}0.82M & 5 min & 2.04 & 0.37 & 29.67 & 0.21 & 0.66 & 2.21 & 0.38 & 31.38 & \cellcolor{rankthird}0.28 & 0.71 \\
FlashWorld & 4.06M & \cellcolor{ranksecond}8 sec & \cellcolor{rankfirst}\textbf{3.25} & \cellcolor{rankfirst}\textbf{0.56} & \cellcolor{ranksecond}31.61 & 0.49 & \cellcolor{rankthird}0.82 & \cellcolor{rankfirst}\textbf{3.69} & \cellcolor{rankfirst}\textbf{0.63} & \cellcolor{ranksecond}31.95 & \cellcolor{ranksecond}0.39 & \cellcolor{ranksecond}0.79 \\
WorldWithin & \cellcolor{rankfirst}\textbf{0.38M} & \cellcolor{rankfirst}\textbf{3 sec} & \cellcolor{ranksecond}3.01 & \cellcolor{ranksecond}0.49 & \cellcolor{rankfirst}\textbf{31.87} & \cellcolor{rankfirst}\textbf{0.80} & \cellcolor{rankfirst}\textbf{0.89} & \cellcolor{ranksecond}2.90 & \cellcolor{ranksecond}0.52 & \cellcolor{rankfirst}\textbf{32.74} & \cellcolor{rankfirst}\textbf{0.46} & \cellcolor{rankfirst}\textbf{0.84} \\
\thickhline
\end{tabular}
\caption{T2V comparison under the matched-camera protocol on 200 evaluation scenes each from RE10K and DL3DV. Photometric Consistency and 3D Consistency use the WorldScore protocol. Lower is better for GS and Time Cost, while higher is better otherwise. Cell background colors indicate whether a method is the \colorbox{rankfirst}{\strut best}, \colorbox{ranksecond}{\strut second best}, or \colorbox{rankthird}{\strut third best} on a metric; best values are also bold. Gaussian counts are shown in millions, and ties after rounding share a rank.}
\label{tab:t2v_main}
\end{table*}

\begin{figure*}[!t]
\centering
\includegraphics[width=\textwidth]{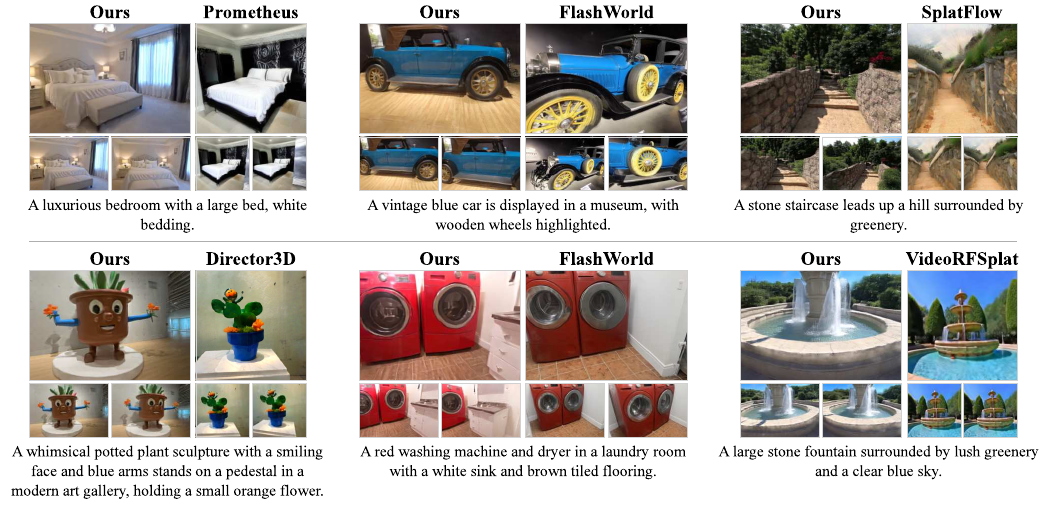}
\caption{Text-to-scene qualitative comparison. Each pair shows three views from WorldWithin and the indicated baseline under the same prompt.}
\label{fig:t2v_qualitative}
\end{figure*}

\begin{table*}[!t]
\centering
{
\small
\setlength{\tabcolsep}{4pt}
\begin{tabular}{@{}l|c|c|ccccccc@{}}
\thickhline
\multicolumn{1}{c|}{\rule{0pt}{5.5ex}\raisebox{6pt}{\textbf{Method}}} & \raisebox{6pt}{GS} & \shortstack{Time\\Cost} & \shortstack{3D\\Consistency} & \shortstack{Photometric\\Consistency} & \shortstack{Object\\Control} & \shortstack{Content\\Alignment} & \shortstack{Style\\Consistency} & \shortstack{Subjective\\Quality} & \raisebox{6pt}{\textbf{Average}} \\
\hline
WonderJourney & 2.82M & 3 min & 83.55 & 78.88 & 41.00 & 48.86 & 53.65 & \cellcolor{rankfirst}\textbf{67.77} & 62.28 \\
WonderWorld & \cellcolor{rankfirst}\textbf{0.30M} & 1 min & \cellcolor{ranksecond}89.15 & 85.06 & \cellcolor{rankfirst}\textbf{53.88} & \cellcolor{rankfirst}\textbf{68.07} & 54.26 & 50.27 & 66.78 \\
LucidDreamer & \cellcolor{rankthird}0.49M & \cellcolor{rankthird}10 sec & \cellcolor{rankthird}88.73 & \cellcolor{ranksecond}90.69 & 42.63 & \cellcolor{ranksecond}67.96 & \cellcolor{rankthird}56.93 & \cellcolor{ranksecond}60.39 & \cellcolor{rankthird}67.89 \\
FlashWorld & 4.06M & \cellcolor{ranksecond}8 sec & 88.61 & \cellcolor{rankthird}89.98 & \cellcolor{rankthird}47.50 & \cellcolor{rankthird}57.57 & \cellcolor{ranksecond}75.16 & \cellcolor{rankthird}51.08 & \cellcolor{ranksecond}68.32 \\
WorldWithin & \cellcolor{ranksecond}0.38M & \cellcolor{rankfirst}\textbf{3 sec} & \cellcolor{rankfirst}\textbf{89.83} & \cellcolor{rankfirst}\textbf{94.16} & \cellcolor{ranksecond}53.38 & 51.50 & \cellcolor{rankfirst}\textbf{77.32} & 45.20 & \cellcolor{rankfirst}\textbf{68.57} \\
\thickhline
\end{tabular}
}
\caption{WorldScore-Static comparison on matched Common200 (\%). GS and Time Cost report Gaussian count and average inference time, and Average covers the six quality metrics. Higher is better for quality and lower for GS and Time Cost. Ranking colors follow Table~\ref{tab:t2v_main}; best values are bold.}
\label{tab:i2v_main}
\includegraphics[width=0.94\textwidth]{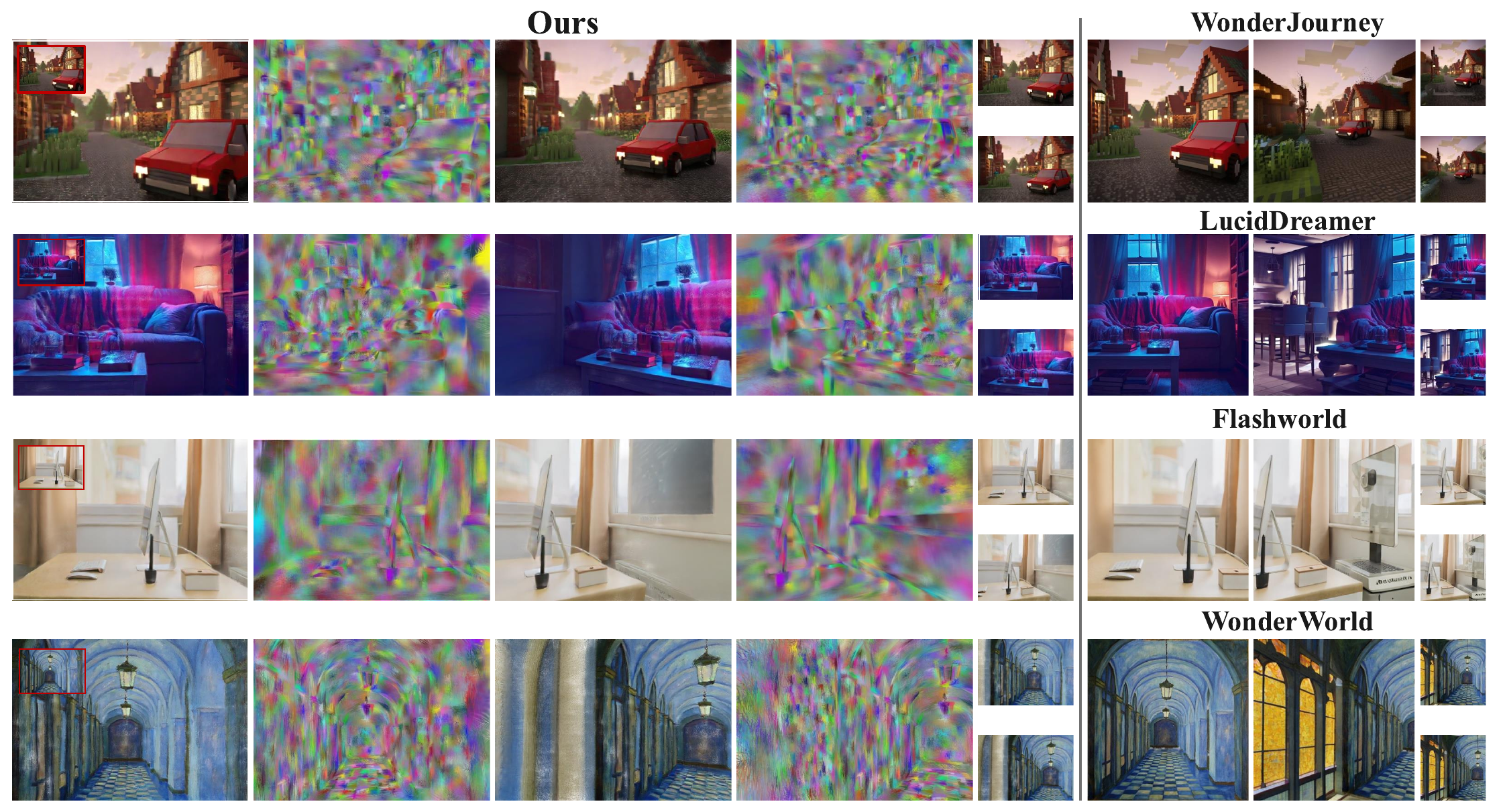}
\captionof{figure}{WorldScore-Static qualitative comparison and cross-view anchor maps. Each row compares WorldWithin with one baseline on the same scene; the red-framed inset is the input reference. WorldWithin shows the first render and anchor map, the final render and anchor map, followed by intermediate views. Gaussians decoded from the same scene register share a fixed pseudocolor across both maps, exposing their persistence across viewpoints.}
\label{fig:worldscore_qualitative}
\end{table*}

\subsection{Scene Distillation with Video Diffusion Scoring}

Fifty-step sampling limits practical inference, and a video diffusion scorer cannot directly evaluate an explicit 3DGS. We therefore render and encode predicted scenes into the video latent space, allowing the scorer to evaluate direct video and scene-rendered samples while distilling the joint generator to four shared-weight steps at scheduler indices $\{0,250,500,750\}$. At sampling step $k$, the model predicts a scene $\mathcal{S}_k$. The next sampling step receives detached source-camera render latents, video hidden states, and scene-register hidden states from the preceding step; otherwise it is a standard conditioned DiT forward.

For distribution matching, let $\hat z_{\mathrm{video}}$ be the direct video latent at source cameras and let $E$ be the VAE encoder. Source- and novel-camera renders are encoded as
\begin{equation}
\begin{aligned}
\hat z_{\mathrm{render}}^{\mathrm{src}}&=E\!\left(\mathcal{R}(\mathcal{S}_k,\mathcal{P}_{\mathrm{src}})\right),\\
\hat z_{\mathrm{render}}^{\mathrm{nov}}&=E\!\left(\mathcal{R}(\mathcal{S}_k,\mathcal{P}_{\mathrm{nov}})\right),
\end{aligned}
\end{equation}
We sample one of these three latents as $x$ and noise it at level $t$. A frozen camera-conditioned video diffusion scorer predicts $v_{\mathrm{real}}$, while an online fake scorer tracks the current generator distribution and predicts $v_{\mathrm{fake}}$. We construct a detached target,
\begin{equation}
x_{\mathrm{target}}=
\mathrm{sg}\!\left[
x-\sigma_t\left(v_{\mathrm{real}}-v_{\mathrm{fake}}\right)
\right]
\end{equation}
and optimize
\begin{equation}
\mathcal{L}_{\mathrm{DMD}}=
\mathrm{E}_{x,t}\!\left[
w_t\left\|x-x_{\mathrm{target}}\right\|_2^2
\right].
\end{equation}
Here, $\mathrm{sg}$ stops gradients. We further align the direct video readout with the render of the same scene at matching source cameras,
\begin{equation}
\mathcal{L}_{\mathrm{cons}}=
\mathrm{E}\!\left[
\left\|\hat z_{\mathrm{render}}^{\mathrm{src}}-
\hat z_{\mathrm{video}}\right\|_2^2
\right].
\end{equation}
This consistency term between the direct video latent and source-camera rendered latent is evaluated only for source-camera samples, for which both latents share cameras; novel-camera renders receive the DMD signal alone. We also attach a weak non-saturating adversarial auxiliary to the online fake scorer \citep{goodfellow2014generative}. Its register states are reshaped according to the latent token grid into a spatial feature map, projected from $d=3072$ to 1,024 channels with a $1\times1$ convolution, and passed through three residual convolutional blocks and a scalar classifier $D_{\mathrm{adv}}$. For generated and matched real latents, both processed by the online fake scorer, we use
\begin{equation}
\begin{aligned}
\mathcal{L}_{\mathrm{adv}}^{G} & =
\mathrm{E}\!\left[\operatorname{softplus}\!\left(-D_{\mathrm{adv}}(H_{\mathrm{fake}})\right)\right],\\
\mathcal{L}_{\mathrm{adv}}^{D} & =
\mathrm{E}\!\big[\operatorname{softplus}\!\left(-D_{\mathrm{adv}}(H_{\mathrm{real}})\right)\\
&\qquad+ \operatorname{softplus}\!\left(D_{\mathrm{adv}}(H_{\mathrm{fake}})\right)\big].
\end{aligned}
\end{equation}
We weight $\mathcal{L}_{\mathrm{adv}}^{G}$ by $0.005$ alongside $\mathcal{L}_{\mathrm{DMD}}+0.25\mathcal{L}_{\mathrm{cons}}$, and update the online scorer and classifier four times per generator update using $\mathcal{L}_{\mathrm{adv}}^{D}$ together with fake-score regression. The frozen real scorer is used only for DMD, not for adversarial classification. For rendered samples, generator-side gradients from these losses pass through the VAE encoder, renderer, anchor-local decoder, and Transformer components that produce the scene-register state. Camera conditioning, latent normalization, and velocity parameterization are aligned between the frozen scorer and the student.

\section{Experiments}

\subsection{Experimental Setup}

\paragraph{Training data and implementation.}
We initialize from Wan2.2 TI2V 5B and jointly support T2V and single-image I2V. Training uses DL3DV-10K \citep{ling2023dl3dv10klargescale} and RealEstate10K \citep{zhou2018stereomagnification} at $480\times704$ on 16 A800 GPUs. Offline DA3 pseudo-depth is used only in Phase~II. WorldWithin uses eight generation views, 2,640 scene registers, and 380,160 Gaussians for all reported results. Distillation uses shared weights at scheduler indices $\{0,250,500,750\}$, with consistency and adversarial weights $0.25$ and $0.005$. The frozen real scorer is a 50-step FlashWorld TI2V checkpoint \citep{li2025flashworldhighquality3dscene}, discarded at inference. Runtime is measured per scene at batch size one on a single A800 80GB GPU, including four-step scene generation and Gaussian rendering but excluding model loading, text encoding, and metric computation.

\subsection{Text-to-Scene Generation}

We evaluate on 200 scenes from the official RealEstate10K test split \citep{zhou2018stereomagnification} and 200 held-out scenes from a fixed 90/10 DL3DV split \citep{ling2023dl3dv10klargescale}. We evaluate publicly runnable scene generators that support camera-conditioned generation under a matched-camera protocol: all methods use the same text prompts and prescribed camera trajectories, and render their generated Gaussian scenes at the same camera poses. Table~\ref{tab:t2v_main} compares Director3D \citep{li2024director3d}, Prometheus \citep{yang2025prometheus}, SplatFlow \citep{go2025splatflow}, FlashWorld \citep{li2025flashworldhighquality3dscene}, and WorldWithin using Q-Align IQA \citep{wu2024qalign}, CLIP-IQA+ \citep{wang2023exploringclip}, CLIPScore \citep{hessel2021clipscore}, and the photometric and 3D consistency metrics from WorldScore \citep{duan2025worldscore}. Following WorldScore, 3D and Photometric Consistency normalize DROID-SLAM reprojection error over valid correspondences and SEA-RAFT forward-backward flow-cycle AEPE between consecutive frames, respectively, measuring geometric stability and appearance flicker under camera motion. WorldWithin achieves the highest CLIPScore, photometric consistency, and 3D consistency on both subsets. Its consistency scores are $0.80/0.89$ on RE10K and $0.46/0.84$ on DL3DV, while FlashWorld leads Q-Align IQA and CLIP-IQA+. Figure~\ref{fig:t2v_qualitative} shows qualitative comparisons, including VideoRFSplat \citep{go2025videorfsplatdirectsceneleveltextto3d}.

\begin{table*}[!t]
\centering
\small
\setlength{\tabcolsep}{2.5pt}
\begin{tabular}{@{}l|c|*{5}{c}|*{5}{c}@{}}
\thickhline
\multicolumn{1}{c|}{\multirow{2}{*}{\textbf{Variant}}} & \multirow{2}{*}{\shortstack{Time\\Cost}} & \multicolumn{5}{c|}{\rule{0pt}{3.2ex}\textbf{RE10K}} & \multicolumn{5}{c}{\textbf{DL3DV}} \\
& & \shortstack{Q-Align\\IQA} & \shortstack{CLIP\\IQA+} & \shortstack{CLIP\\Score} & \shortstack{Photometric\\Consistency} & \shortstack{3D\\Consistency} & \shortstack{Q-Align\\IQA} & \shortstack{CLIP\\IQA+} & \shortstack{CLIP\\Score} & \shortstack{Photometric\\Consistency} & \shortstack{3D\\Consistency} \\
\hline
w/o Phase I & -- & \multicolumn{10}{c}{Failed to converge: training loss does not decrease} \\
Phase I only & \cellcolor{ranksecond}50 sec & 1.18 & 0.27 & 19.54 & 0.00 & 0.41 & 1.04 & 0.21 & 20.03 & 0.00 & 0.30 \\
w/o DMD & \cellcolor{ranksecond}50 sec & 2.02 & 0.39 & 30.35 & 0.74 & 0.79 & 1.89 & 0.36 & \cellcolor{rankthird}31.77 & 0.43 & \cellcolor{rankthird}0.80 \\
Phase II Scorer & \cellcolor{rankfirst}\textbf{3 sec} & \cellcolor{ranksecond}2.93 & \cellcolor{rankthird}0.43 & \cellcolor{ranksecond}31.48 & \cellcolor{ranksecond}0.79 & \cellcolor{rankfirst}\textbf{0.91} & \cellcolor{ranksecond}2.66 & \cellcolor{ranksecond}0.48 & 31.62 & \cellcolor{rankfirst}\textbf{0.47} & \cellcolor{ranksecond}0.83 \\
w/o Dropout & \cellcolor{rankfirst}\textbf{3 sec} & \cellcolor{rankthird}2.91 & \cellcolor{ranksecond}0.44 & \cellcolor{rankthird}31.23 & \cellcolor{rankthird}0.78 & \cellcolor{rankthird}0.83 & \cellcolor{rankthird}2.62 & \cellcolor{rankthird}0.45 & \cellcolor{ranksecond}31.91 & \cellcolor{rankthird}0.44 & 0.78 \\
Full Model & \cellcolor{rankfirst}\textbf{3 sec} & \cellcolor{rankfirst}\textbf{3.01} & \cellcolor{rankfirst}\textbf{0.49} & \cellcolor{rankfirst}\textbf{31.87} & \cellcolor{rankfirst}\textbf{0.80} & \cellcolor{ranksecond}0.89 & \cellcolor{rankfirst}\textbf{2.90} & \cellcolor{rankfirst}\textbf{0.52} & \cellcolor{rankfirst}\textbf{32.74} & \cellcolor{ranksecond}0.46 & \cellcolor{rankfirst}\textbf{0.84} \\
\thickhline
\end{tabular}
\caption{T2V ablations under the protocol of Table~\ref{tab:t2v_main}. All variants use eight views, 2,640 registers, and a fixed budget of 380,160 Gaussians. Time Cost is 50 sec for the 50-step variants and 3 sec after four-step DMD. Cell colors follow Table~\ref{tab:t2v_main}.}
\label{tab:t2v_ablation}
\end{table*}

\begin{figure*}[!t]
\centering
\includegraphics[width=\textwidth]{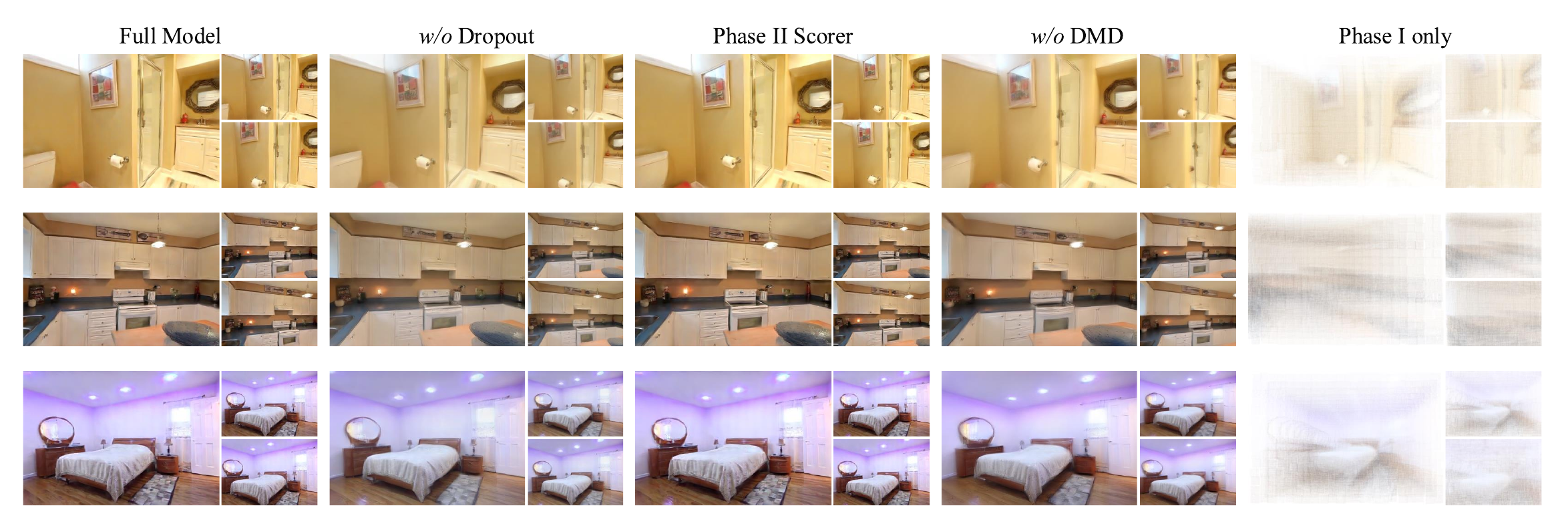}
\caption{I2V qualitative ablations and training-stage diagnostics. Columns show Full Model, w/o Dropout, Phase~II Scorer, w/o DMD, and Phase~I only. Each row shows one scene from three cameras. Phase~I alone establishes a visible Gaussian scaffold but lacks refined appearance. The w/o Phase~I variant is omitted because its training loss does not decrease.}
\label{fig:i2v_ablation_qualitative}
\end{figure*}

\subsection{Image-to-Scene Generation}

\paragraph{WorldScore-Static protocol.}
We form Common200 by fixing a random sample of 200 cases from the 1,600 single-path WorldScore-Static cases \citep{duan2025worldscore}. All methods are evaluated on identical reference images, prompts, and camera trajectories using native inference.

\paragraph{Quantitative comparison.}

Table~\ref{tab:i2v_main} reports the six WorldScore-Static metrics and their mean. WorldWithin achieves the highest 3D consistency ($89.83$) and photometric consistency ($94.16$), resulting in the best overall score of $68.57$. Notably, it generates a scene with $0.38$M Gaussians in $3$ seconds on average, versus $4.06$M Gaussians and $8$ seconds for FlashWorld~\citep{li2025flashworldhighquality3dscene}, alongside LucidDreamer~\citep{chung2023luciddreamerdomainfreegeneration3d}, WonderWorld~\citep{yu2025wonderworldinteractive3dscene}, and WonderJourney~\citep{yu2024wonderjourneygoing}.

\paragraph{Qualitative comparison.}

Figure~\ref{fig:worldscore_qualitative} compares four baselines across trajectory views. For WorldWithin, the first and final renders are paired with their anchor maps. In each map, Gaussians decoded from the same scene register share a deterministic pseudocolor, while keeping the geometry, opacity, and visibility of the rendered 3DGS. Matching colored shapes across distant views thus identify Gaussian groups from the same register even under viewpoint and occlusion changes, directly visualizing cross-view persistence beyond RGB similarity (Table~\ref{tab:i2v_main}).

\subsection{Ablation Studies}

Table~\ref{tab:t2v_ablation} reports T2V ablations, while Figure~\ref{fig:i2v_ablation_qualitative} shows matched I2V cases. We ablate register-wise Gaussian dropout, scorer choice, structured initialization, and distillation. Phase~II Scorer replaces the frozen FlashWorld scorer with our frozen 50-step Phase~II video generator under identical settings.

Full Model gives the strongest overall result. Phase~II Scorer preserves competitive consistency but lowers perceptual quality and text alignment, showing that our framework can use its own Phase~II scorer while benefiting from a stronger video prior. Removing register-wise dropout or DMD degrades performance, confirming the value of novel-view gradient coverage and four-step post-training. Phase~I alone forms visible Gaussian fields without rendering refinement; severe ghosting exceeds the WorldScore flow-cycle cap, giving zero Photometric Consistency.

Without Phase~I, random scene registers and a random Gaussian decoder receive only the Phase~II rendering objective. The training loss does not decrease and no valid scene emerges, so we report failure without metrics.

\section{Conclusion}

We presented WorldWithin, a native 3D scene generator in world space with video diffusion priors. Scene registers evolve jointly with video tokens, while structured initialization and rendering refinement learn a persistent 3DGS, and video diffusion scoring distills generation to four steps. WorldWithin achieves strong 3D and photometric consistency across T2V and I2V using 0.38M Gaussians in 3 seconds. While fixed Gaussian allocation gives predictable latency, it may underrepresent large or intricate scenes. Future work will explore adaptive Gaussian allocation without sacrificing efficiency, extend the scene state to dynamic 3D Gaussian representations \citep{wang2025gaussianhead}, and couple persistent 3D environments with human-centered machine intelligence such as affective perception \citep{liu2026eeg}.

\section*{Acknowledgments}
This work was supported by the National Natural Science Foundation of China (No. 62672298), sponsored by the Natural Science Foundation of Shanghai (No. 26YL1408000), and supported by the Fundamental Research Funds for the Central Universities (YG2024QNA44).

\bibliography{aaai2027}

\end{document}